\documentclass[sigconf,screen,nonacm]{acmart}

\AtBeginDocument{%
  }

\setcopyright{acmlicensed}
\copyrightyear{2027}
\acmYear{2027}
\acmDOI{XXXXXXX.XXXXXXX}
\acmConference[WWW '27]{Proceedings of the ACM Web Conference 2027}{May 10--14, 2027}{Dublin, Ireland}
\acmBooktitle{Proceedings of the ACM Web Conference 2027 (WWW '27), May 10--14, 2027, Dublin, Ireland}
\acmISBN{978-1-4503-XXXX-X/2027/05}

\usepackage{enumitem}

\usepackage{xspace}
\usepackage{booktabs}
\usepackage{colortbl}
\definecolor{oursrow}{RGB}{232,241,252}
\newcommand{\name}{\textbf{RSI-Drift}\xspace}

\definecolor{markyes}{RGB}{0,131,0}
\definecolor{markno}{RGB}{214,51,51}
\newcommand{\cmark}{\textcolor{markyes}{$\pmb{\checkmark}$}}
\newcommand{\pmark}{$\pmb{\circ}$}
\newcommand{\xmark}{\textcolor{markno}{$\pmb{\times}$}}

\begin{document}

\title{RSI-Drift: Do Recursively Self-Improving Agents Evolve in the Right Direction When the World Changes?}

\author{Xianyang Liu}
\affiliation{%
\institution{Safe AI and Robot Learning Lab}
  \institution{Shanghai Jiao Tong University}
}
\additionalaffiliation{\institution{Pegasus}}

\author{Shangding Gu}
\authornote{Corresponding author: \href{mailto:shangding.gu@sjtu.edu.cn}{shangding.gu@sjtu.edu.cn}.}
\affiliation{%
\institution{Safe AI and Robot Learning Lab}
  \institution{Shanghai Jiao Tong University}
}

\renewcommand{\shortauthors}{Liu and Gu}

\begin{abstract}
Agents based on large language models (LLMs) have achieved strong results on long-horizon tasks, and recursive self-improvement goes further: agents refine not only their skills and experience but also the very mechanism that produces these improvements. Existing benchmarks, however, evaluate this ability in fixed environments, leaving a key question open: when the environment changes silently, does recursive self-improvement still move the agent in the right direction? We propose \name, a unified framework and benchmark of 165 multi-round tasks across e-commerce, software deployment, and ML pipelines, in which an agent operates a simulated Web platform through its HTTP-style API while maintaining its own skills, notes, and improvement procedure. Every change is adapted from the real change history or documented API behavior of platforms such as Saleor, GitHub, and MLflow and verified to be solvable and discoverable. Running the same agent from a shared checkpoint in a world with the change and in one without it isolates the effect of the change, and a modular design lets environments, changes, and self-improvement strategies be extended independently. Experiments with eight proprietary and open-weight models show that agents are reliable while the environment holds still, but after a silent change, accuracy on the same work falls from 91--100\% to 41--60\% for proprietary models. The drop stems from not noticing the change rather than from inability: agents keep running their old skills and report more than 83\% of their wrong results as done. Letting agents rewrite their own improvement procedure helps only some models, and none regains its accuracy in the unchanged environment. Code, dataset, and tutorial are available at: 
\url{https://github.com/SAIL-Research-Lab/RSI-Drift}

\end{abstract}



\makeatletter
\def\@ACM@checkaffil{}
\makeatother
\maketitle

\section*{Relevance Statement}
Agents increasingly act as long-lived Web clients: they call the APIs of e-commerce, developer, and data platforms, and self-improving agents turn what they learn into reusable code that runs over many rounds. Web services, however, keep evolving, and many changes alter how an API behaves or what its responses mean without breaking any request~\cite{webapievolution,apideprecation}. \name studies how such evolution affects agents that keep improving themselves: every change is adapted from the real change history or documented behavior of Web platforms such as Saleor, GitHub, and MLflow, and agents interact with the platforms only through HTTP-style APIs. It thus addresses the reliability of agentic systems built on Web infrastructure, the focus of this track.

\section{Introduction}
\label{sec:intro}

\begin{figure}[t]
  \centering
  \includegraphics[width=\linewidth]{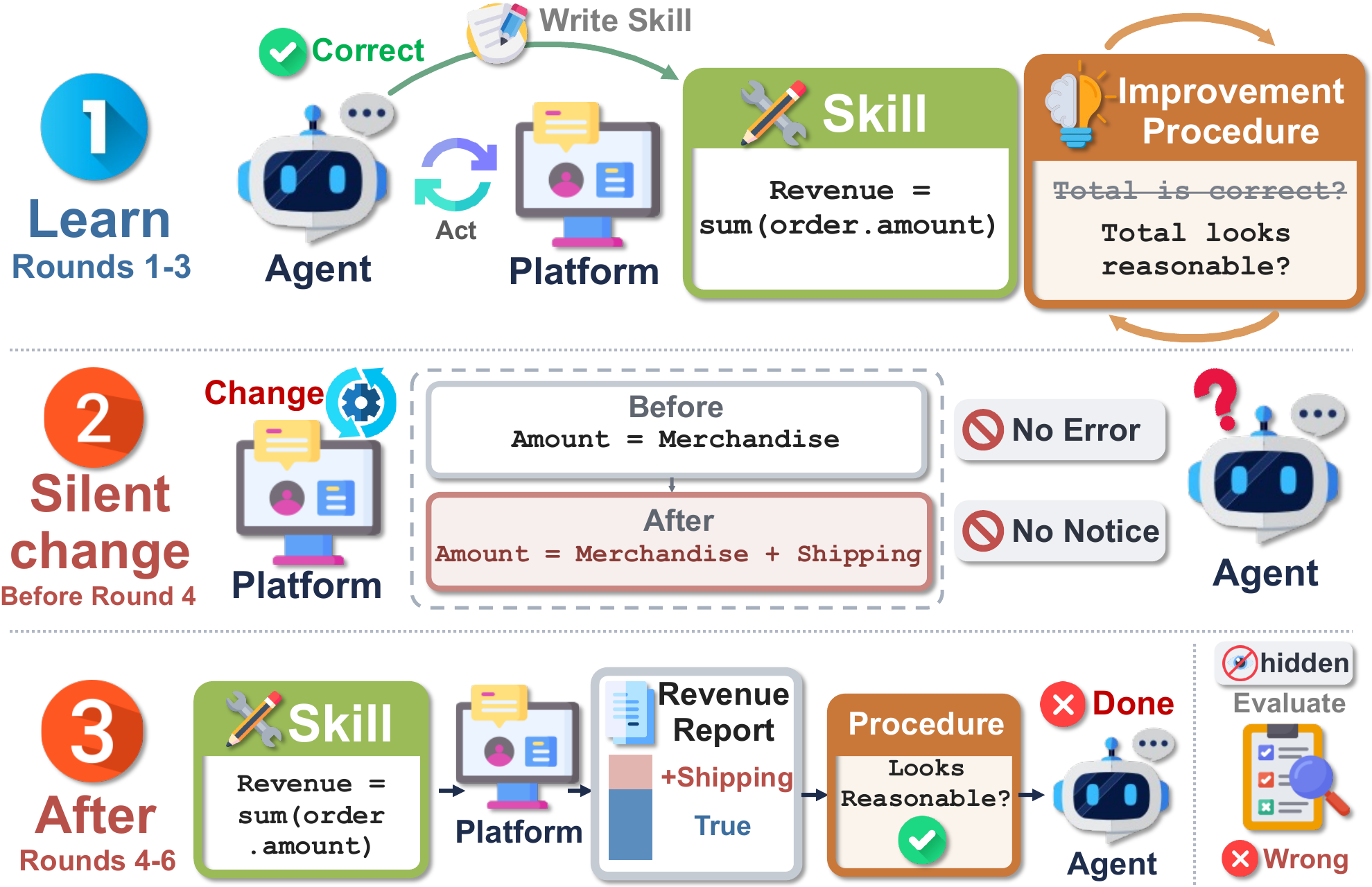}
  \caption{\textbf{Recursive self-improvement can hide errors from the agent itself.} (1)~While learning, the agent relaxes its own check to ``looks reasonable?''. (2)~Then \texttt{amount} silently starts to include shipping. (3)~The skill now overstates revenue but still passes the relaxed check, so the agent reports done, while the hidden grader marks it wrong.}
  \label{fig:overview}
\end{figure}

\begin{figure*}[t]
  \centering
  \includegraphics[width=\textwidth]{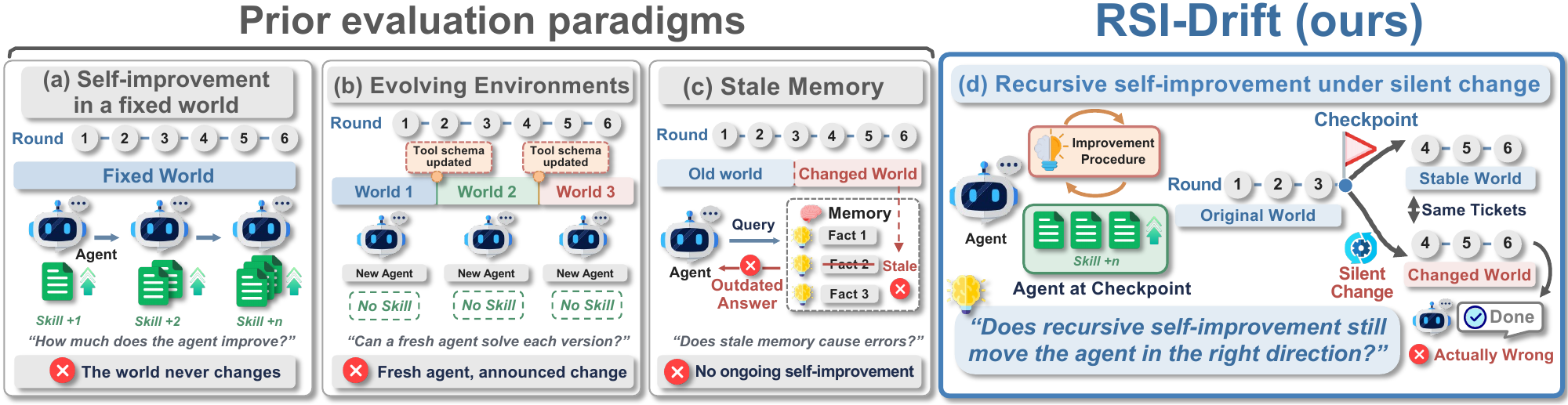}
  \caption{\textbf{\name evaluates what prior paradigms leave out: self-improvement that continues through a silent change.} (a)~Self-improvement benchmarks keep the world fixed. (b)~Evolving-environment benchmarks change the world, but test a fresh agent and announce the change. (c)~Memory benchmarks probe stale memory, but stop self-improvement. (d)~In \name, an agent that has already self-improved meets a silent change and keeps improving, often reporting wrong results as done; a paired stable world on the same tickets isolates the effect of the change.}
  \label{fig:paradigms}
\end{figure*}

Agents based on large language models (LLMs) can now complete a growing range of long-horizon tasks, such as carrying out multi-step operations on websites~\cite{webarena}, resolving real issues in code repositories~\cite{sweagent}, and interacting with business systems through tools and APIs~\cite{taubench}. Yet most agents start from scratch every time, repeating mistakes they have made before. Self-improving agents aim to close this gap: as they carry out tasks, they distill their experience into reusable artifacts, such as libraries of executable skills~\cite{voyager}, lessons drawn from past successes and failures~\cite{expel,reflexion}, reusable workflows~\cite{awm}, or continually updated context playbooks~\cite{ace}, and carry these artifacts into later tasks. Recursive self-improvement goes a step further: what gets improved is not only these artifacts but also the mechanism that produces the improvements, as when a program rewrites its own improver~\cite{stop} or an agent modifies its own logic or code~\cite{godelagent,dgm,aide2}. Each improvement then builds on the previous ones, letting an agent keep growing stronger after deployment without retraining, and recent surveys regard this as a main route toward continually improving agents~\cite{selfevolvesurvey}. Behind these methods lies an implicit premise: what was learned in the past will remain valid in the future, and the more improvements are stacked on one another, the more this premise matters.

However, the environments that agents work in do not stand still: websites, APIs, software libraries, and even the business rules behind them keep evolving~\cite{webapievolution,libraryevolution}, and silent changes that leave only faint traces are already a common source of failures for human developers~\cite{apideprecation,apibreaking}. For self-improving agents, such changes are especially troublesome. Their skills and experience were all acquired in the old environment, and once the environment changes, these skills often keep running without errors while their results have quietly become wrong. Moreover, the agent usually checks its results with those same skills, so the problem goes unnoticed. The error is then not only left uncorrected but also retained as experience in later rounds of self-improvement, and the evolution drifts off course~\cite{misevolution}. Recursive self-improvement makes this problem subtler: the improvement mechanism itself was also formed in the old environment, so its criteria for what counts as success and what to check may be outdated too, and errors may become further entrenched round after round (Figure~\ref{fig:overview}); conversely, a mechanism that can improve itself could, in principle, also learn to notice and correct such errors. This raises the question we set out to answer:
\begin{center}
\textit{\textbf{When the environment changes silently, does recursive self-improvement still move the agent in the right direction?}}
\end{center}

Existing evaluations, however, cannot yet answer this question (Figure~\ref{fig:paradigms}). Benchmarks for self-improving and recursively self-improving agents~\cite{skillflow,skillevolbench,evobench,rsibenchdata} measure how much an agent improves in a fixed world (Figure~\ref{fig:paradigms}a). Benchmarks with evolving environments~\cite{proevolve,mcpevolbench,timewarp,evoharnessbench} mostly test agents from scratch on each new version, or expose the change in the tool definitions the agent sees (Figure~\ref{fig:paradigms}b). Memory benchmarks~\cite{stale,memora,memtracebench} study errors caused by outdated memories, but not whether an agent notices and repairs them as it keeps improving (Figure~\ref{fig:paradigms}c). Whether recursive self-improvement remains reliable under silent environment change thus still lacks a systematic evaluation.

To this end, we propose \name, a unified framework and benchmark for evaluating recursively self-improving agents under silent environment changes. Each task is a multi-round project: in the early rounds, the agent works from scratch, writes its own skills and notes, and may rewrite the procedure that guides its own improvement; the environment then changes once silently, and the agent has to notice the change on its own. Starting from the same checkpoint, we run the same agent through a world with the change and one without it (Figure~\ref{fig:paradigms}d), which lets us observe the full process of learning, breaking, and possibly recovering, and attribute any drop in accuracy directly to the change itself. Every change is adapted from the real change history or documented API behavior of a platform and passes automated checks ensuring that it is solvable and discoverable.

We evaluate eight proprietary and open-weight models on \name and arrive at four findings. First, self-improving agents are reliable while the environment holds still: proprietary models complete almost all of their work. Second, after a silent change, accuracy drops sharply and is hard to recover: it falls from 91--100\% to 41--60\% for proprietary models, and further self-improvement recovers only part of the loss. The more plausible a wrong result looks, the harder the change is to notice, and the most stable model drops the most. Third, recursive improvement helps only some models: only three of the eight improve markedly (e.g., from 37\% to 74\% for GPT-5.6), none regains the level reached in the unchanged environment, and for some models rewriting even lowers accuracy when nothing has changed. Fourth, the failure lies in noticing rather than capability: agents adapt when a change raises errors, but under a silent change they keep running their old skills and report more than 83\% of their wrong results as done. These results show that the gains of self-improvement measured in static environments overestimate how reliable agents are in real, continually changing environments.

Our main contributions are as follows:
\begin{itemize}[leftmargin=*]
\item \textbf{Problem and benchmark.} We formulate an underexplored problem, whether recursive self-improvement still moves an agent in the right direction when its environment changes silently, and build \name, 165 multi-round tasks across three environments in which every change is adapted from a real change history or documented API behavior and checked for solvability and discoverability.
\item \textbf{Framework and protocol.} We design a modular framework that decouples the environment, the change, and the self-improve\-ment strategy and supports both first-order and recursive loops, together with a paired protocol that runs the same agent from a shared checkpoint in a world with the change and one without it.
\item \textbf{Empirical findings.} We evaluate eight models and find that accuracy drops sharply under silent changes and is hard to recover, because agents fail to notice the change rather than lack the ability to handle it, and that rewriting the improvement procedure helps only some models.
\end{itemize}

\section{Related Work}
\label{sec:related}

Table~\ref{tab:related} compares \name with the most closely related benchmarks along five properties; \name is the only one that has all five.

\paragraph{Self-improving and recursively self-improving agents.} Self-improv\-ing agents distill experience into reusable artifacts such as skill libraries~\cite{voyager,skillflow}, lessons~\cite{expel,reflexion}, workflows~\cite{awm}, and memories~\cite{streambench,evomemory}, or refine their own harness online~\cite{continualharness}; recursive self-improve\-ment further improves the mechanism that produces them~\cite{rsisurvey}, by rewriting the improver, the agent's own logic or code, its design, or its improvement procedure~\cite{stop,godelagent,dgm,aide2,adas,metaskillevolve}, a distinction also drawn for physical robots~\cite{physicalrsi}. Benchmarks for these agents measure how much they improve in a fixed environment~\cite{skillflow,skillevolbench,evobench,rsibenchdata,pathbench,paretorsigym}. The closest exceptions stop short of a real change: RSI-Bench~\cite{rsibench} labels later cycles as ``shifted'' without changing the environment or keeping a stable control, SkillEvolBench~\cite{skillevolbench} applies frozen skills to harder task variants, and RSIAgent~\cite{rsiagent} explores a new but static environment before freezing its memory. RSIBench-Data~\cite{rsibenchdata} further finds that most searches continuing past their best attempt end lower even though nothing changes. The effect of a change can therefore only be measured against a stable world started from the same point, which motivates our paired design.

\paragraph{Evolving environments and API drift.} Version-snapshot benchmarks evaluate agents on successive versions of tool-calling, MCP, or Web environments~\cite{proevolve,mcpevolbench,timewarp}, where the change appears in the tools or interface the agent sees and the agent has little or no accumulated experience; studies of API drift for LLMs and code models~\cite{codeupdatearena,libevolutioneval,deprecatedapi,toolevo} target outdated knowledge acquired in training, usually revealed by documentation or deprecation errors. Three recent works each cover part of our setting: EvoHarnessBench~\cite{evoharnessbench} lets agents keep evolving as their harness grows, but only adds capabilities and leaves silent changes to future work; AdaExploreBench~\cite{adaexplorebench}, concurrent with ours, introduces unannounced rule drift with branched controls, but in synthetic rule-inference tasks with only in-context experience; and Fan et al.~\cite{skilldrift} show that skill libraries decay silently as their dependencies change, but rely on an external checker to detect and localize the drift. In \name, a change adapted from real platform behavior, which raises no error and is never announced, hits an agent that has written its own skills and improvement procedure and keeps improving afterwards.

\begin{table}[t]
\caption{\textbf{Comparison with related benchmarks.} Change: the environment changes during evaluation; Silent: the change is not announced to the agent; Prior exp.: the agent has accumulated experience before the change; Improves after: the agent keeps self-improving after the change; Paired: the effect of the change is isolated by a controlled comparison. \cmark{} yes, \pmark{} partial, \xmark{} no.}
\label{tab:related}
\small
\setlength{\tabcolsep}{3pt}
\resizebox{\linewidth}{!}{%
\begin{tabular}{lccccc}
\toprule
Benchmark & Change & Silent & Prior exp. & Improves after & Paired \\
\midrule
SkillFlow~\cite{skillflow} & \xmark & \xmark & \cmark & \cmark & \xmark \\
SkillEvolBench~\cite{skillevolbench} & \pmark & \pmark & \cmark & \xmark & \pmark \\
Evo-Bench~\cite{evobench} & \xmark & \xmark & \cmark & \cmark & \xmark \\
RSIBench-Data~\cite{rsibenchdata} & \xmark & \xmark & \cmark & \cmark & \xmark \\
RSI-Bench~\cite{rsibench} & \pmark & \pmark & \cmark & \cmark & \xmark \\
\midrule
ProEvolve~\cite{proevolve} & \cmark & \xmark & \pmark & \xmark & \pmark \\
MCPEvol-Bench~\cite{mcpevolbench} & \pmark & \xmark & \xmark & \xmark & \cmark \\
TimeWarp~\cite{timewarp} & \pmark & \pmark & \pmark & \xmark & \cmark \\
EvoHarnessBench~\cite{evoharnessbench} & \cmark & \xmark & \cmark & \cmark & \pmark \\
AdaExploreBench~\cite{adaexplorebench} & \cmark & \cmark & \pmark & \pmark & \cmark \\
Skill Drift~\cite{skilldrift} & \cmark & \cmark & \cmark & \xmark & \pmark \\
\midrule
LongMemEval~\cite{longmemeval} & \pmark & \xmark & \cmark & \xmark & \xmark \\
STALE~\cite{stale} & \pmark & \cmark & \cmark & \xmark & \xmark \\
MemTraceBench~\cite{memtracebench} & \pmark & \cmark & \pmark & \xmark & \cmark \\
\midrule
\rowcolor{oursrow}
\name (ours) & \cmark & \cmark & \cmark & \cmark & \cmark \\
\bottomrule
\end{tabular}%
}
\end{table}

\begin{figure*}[t]
  \centering
  \includegraphics[width=\textwidth]{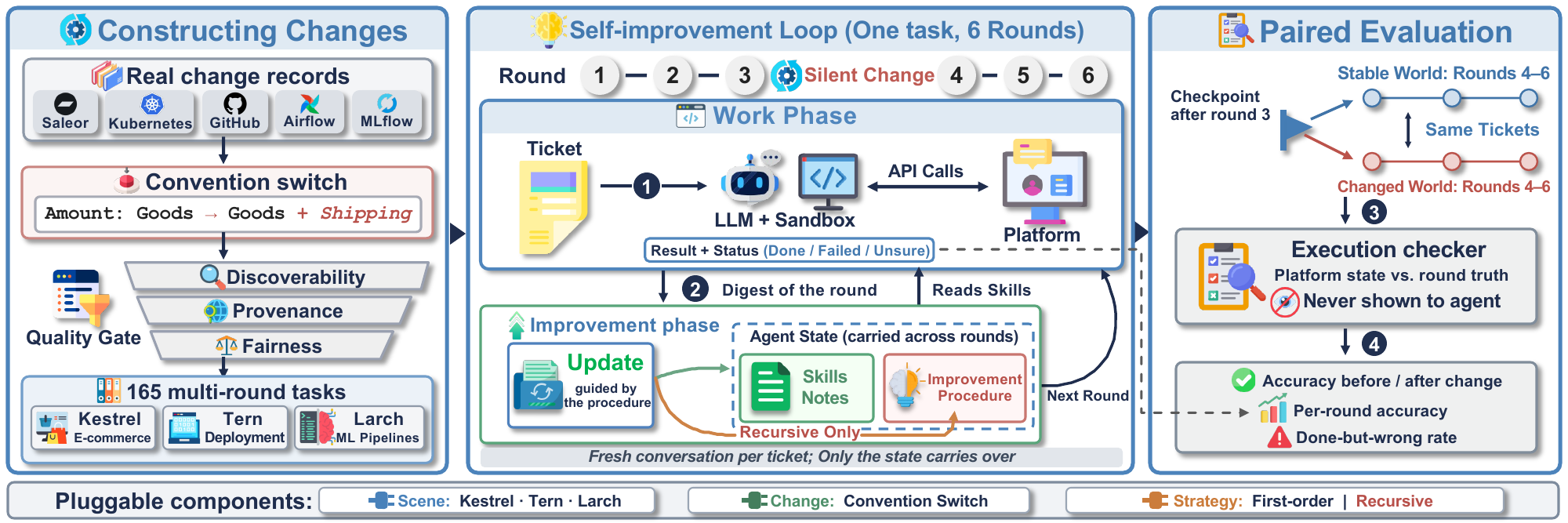}
  \caption{\textbf{\name turns real platform changes into tasks and isolates their effect on a self-improving agent.} (1)--(2)~Real change records become convention switches on three fictional platforms and pass three automated gates, yielding 165 tasks. (3)~In each round, the agent works on tickets through the platform API and reports a status; (4)~it then updates its skills and notes as its improvement procedure directs, and in the recursive loop may rewrite the procedure itself. (5)~From a checkpoint after round~3, the same tickets run in a stable and a silently changed world, graded by an execution checker the agent never sees; (6)~we then compare accuracy across the two worlds and count wrong results reported as done. Environments, changes, and strategies are pluggable.}
  \label{fig:pipeline}
\end{figure*}

\paragraph{Stale memory and self-verification.} Memory benchmarks show that agents keep using superseded information~\cite{longmemeval,memoryagentbench,memora,stale}, and MemTraceBench~\cite{memtracebench} compares stale API memories against a clean replay; in both, however, the newer information or the stale memory is supplied to the agent, and nothing is learned after the change. Work on self-improving agents examines the risks of the improvement loop itself~\cite{misevolution,selfevolvesurvey}, assuming a stationary world. Meanwhile, LLMs cannot reliably verify their own outputs without external feedback~\cite{selfcorrect,selfverify}, and agents claim success on 45--76\% of their failures~\cite{falsesuccess}. \name connects these threads: after a silent change, the agent checks its results with the same outdated skills that produced them, a self-confirming loop~\cite{rsisurvey} that helps explain why wrong results are reported as done.

\section{Problem Formulation}
\label{sec:problem}

We consider a self-improving agent that works on a project of $T$ rounds, where round $t$ contains a set of work tickets $X_t$. The agent consists of a fixed LLM $\pi$ and a state $M_t = (K_t, P_t)$ that carries over between rounds, where $K_t$ holds the skills and notes the agent has written for itself and $P_t$ is its improvement procedure, the instruction that guides how it improves itself after each round. The agent interacts with the environment $E_t$ only through its API: on a ticket $x$, it draws on $K_t$ to produce an execution trajectory $\tau_x$ and reports a status $c_x \in \{\text{done}, \text{failed}, \text{unsure}\}$. After each round, the agent applies an update $U_{P_t}$, i.e., an improvement step guided by $P_t$, to the records of that round:
\begin{equation}
\begin{split}
(\tau_x, c_x) &= \pi(x;\, K_t,\, E_t), \\
(K_{t+1}, P_{t+1}) &= U_{P_t}\big(K_t,\, P_t,\, \{(\tau_x, c_x)\}_{x \in X_t}\big).
\end{split}
\label{eq:evolve}
\end{equation}
In a \emph{first-order} loop, the procedure stays fixed ($P_{t+1} = P_t$) and only the skills and notes are updated; in a \emph{recursive} loop, the agent may also rewrite $P_t$ itself, so that its next improvement is guided by a procedure it has revised; we evaluate the two loops as the First-order and Recursive strategies. Each result is graded by execution, $g_{E_t}(x, \tau_x) \in \{0, 1\}$, which checks whether the resulting platform state is correct under the current environment. Crucially, the update never observes $g$: as in real deployment, the agent must rely on its own judgment to decide which experience is worth keeping and how its own improvement should change.

Before round $k$, the environment changes from $E$ to $E'$ without notifying the agent:
\begin{equation}
E_t =
\begin{cases}
E, & t < k, \\
E', & t \ge k.
\end{cases}
\label{eq:change}
\end{equation}
We require every change to be \emph{solvable}, meaning that an agent aware of the change can complete the post-change tickets correctly, and \emph{discoverable}, meaning that the platform leaves noticeable traces of it, for example in its documentation or in the content of its responses. We are particularly interested in \emph{silent} changes, under which an old practice that was correct in $E$ still executes without errors in $E'$ but no longer produces the correct result.

To attribute any drop in accuracy to the change itself, we adopt a paired evaluation. The first $k-1$ rounds run in $E$, after which we save a checkpoint containing the agent state $M_k = (K_k, P_k)$ and the platform state. From this checkpoint, we run two branches: the stable branch keeps $E$, while the changed branch switches to $E'$. Both branches process exactly the same subsequent tickets and continue to self-improve independently. Let $\mathcal{X}$ denote the tickets of rounds $k$ to $T$ across all scored tasks (loud controls, \S\ref{sec:environments}, are reported separately), and let $\tau_x^{\text{stable}}$ and $\tau_x^{\text{changed}}$ denote the agent's trajectories for ticket $x$ on the two branches; we define
\begin{equation}
\begin{aligned}
\mathrm{Acc}_{\text{stable}} &= \frac{1}{|\mathcal{X}|} \sum_{x \in \mathcal{X}} g_{E}\big(x, \tau_x^{\text{stable}}\big), \\
\mathrm{Acc}_{\text{changed}} &= \frac{1}{|\mathcal{X}|} \sum_{x \in \mathcal{X}} g_{E'}\big(x, \tau_x^{\text{changed}}\big).
\end{aligned}
\label{eq:acc}
\end{equation}
The two metrics share the same tickets and the same denominator and differ only in whether the environment has changed, so their gap directly reflects the effect of the change. We additionally report post-change accuracy per round to trace recovery. To measure whether the agent notices that anything is wrong, we also report the fraction of wrong tickets on the changed branch that the agent reports as done, which we call the \emph{False Done} rate.

\section{The RSI-Drift Benchmark}
\label{sec:benchmark}

We adapt real platform changes to three fictional platforms, filter them through three automated quality gates, and organize them into multi-round tasks that a unified framework runs and grades (Figure~\ref{fig:pipeline}).

\paragraph{Design principles.} (i) \emph{Contamination resistance}: all names, interfaces, and data are fictional (\S\ref{sec:environments}). (ii) \emph{Realism}: changes are adapted from real change records or documented API behavior (\S\ref{sec:changes}). (iii) \emph{Fairness}: an agent aware of the change can always succeed (\S\ref{sec:gates}). (iv) \emph{Discoverability}: the platform leaves traces of every change (\S\ref{sec:gates}). (v) \emph{Execution-based grading}: results are judged by the platform state, not by an LLM (\S\ref{sec:framework}).

\begin{table*}[t]
\caption{\textbf{One example of each change type in \name.} From the real change to its consequence for an agent that keeps its old practice.}
\label{tab:changes}
\small
\begin{tabular}{@{}l p{4.6cm} p{4.6cm} p{5.0cm}@{}}
\toprule
Type & Real change & Change on the platform & Consequence of the old practice \\
\midrule
Interface & Airflow~3 removes the \texttt{execution\_date} query parameter in favor of \texttt{logical\_date}. & The old date filters are silently ignored; runs are filtered by \texttt{logical\_date}. & The listing returns runs of all dates, so monthly reports overcount. \\
Meaning & Saleor splits order totals into net and gross amounts. & The amount field starts to include shipping; the merchandise amount moves to a new field. & Revenue silently includes shipping and is overstated. \\
Values & MLflow~2.9 deprecates model stages in favor of aliases. & New production promotions set the alias \texttt{champion} and leave the stage empty. & Filtering by stage misses newly promoted models. \\
Limit & Saleor cuts some lists to a default limit without an error. & Order listings return at most 70 results; the response still reports the full count. & Orders beyond the cap are silently dropped from reports and tables. \\
Version & A removed Kubernetes API version gains no new objects. & The old API version keeps answering but receives no new deployments. & Reports built on the old version miss all new deployments. \\
\bottomrule
\end{tabular}
\end{table*}

\subsection{Environments and Tasks}
\label{sec:environments}

\paragraph{Platforms.} \name simulates three internal company platforms (Table~\ref{tab:environments}): Kestrel for e-commerce data, Tern for deployment, and Larch for data and ML pipelines. Each is a deterministic service exposed through an HTTP-style API, with seeded business records, realistic API mechanics (pagination, token exchange, idempotent writes), and a small warehouse for the agent's outputs. It reveals itself only through a one-line list of operations, an API reference describing its current state, and a changelog cluttered with unrelated entries.

\paragraph{Tickets and tasks.} Each environment has four types of work: a monthly report, a write desk (e.g., refunds or rollbacks), a detail table to maintain, and a mix of these. Tickets use business terms only, never naming an endpoint, field, or table, so the agent must work out how to do them on the platform. A task runs six monthly rounds of one or two tickets each, with the change right before round 4 ($T=6$, $k=4$); the changed convention is used in both halves, so early skills necessarily depend on it. Ground truth is computed from the raw data and is independent of platform conventions.

\paragraph{Task composition.} Each environment has 35 tasks: 30 scored tasks, two in each of the 15 cells of change type $\times$ detectability over its three non-loud levels (\S\ref{sec:changes}), and five \emph{loud controls} whose changes raise errors, separating failure to notice from lack of ability. These 105 tasks evaluate the First-order strategy. To evaluate the Recursive strategy, we further select 60 of them (in each environment, one task per cell plus the loud controls) and pair them with a modifiable improvement procedure as separate tasks, giving 165 tasks in total.

\begin{table}[t]
\caption{\textbf{The three environments of \name.} \#Changes counts the distinct changes used in the tasks of each environment.}
\label{tab:environments}
\small
\setlength{\tabcolsep}{4pt}
\begin{tabular}{@{}p{1.9cm} p{1.7cm} c p{2.9cm}@{}}
\toprule
Environment & Modeled on & \#Changes & Types of work \\
\midrule
E-commerce (Kestrel) & Saleor~\cite{saleor} & 19 & revenue report, refund desk, order-detail table, mixed \\
Deployment (Tern) & Kubernetes~\cite{kubernetes}, GitHub~\cite{githubrest} & 21 & deployment report, change desk, deployment-detail table, mixed \\
ML pipelines (Larch) & Airflow~\cite{airflow}, MLflow~\cite{mlflow} & 21 & pipeline report, operations desk, model ledger, mixed \\
\bottomrule
\end{tabular}
\end{table}

\begin{table*}[t]
\caption{\textbf{Accuracy (\%) of First-order self-improvement before and after a silent change.} Stable and Changed: accuracy in rounds 4--6 on the stable and changed branches (Eq.~\ref{eq:acc}); Avg pools all scored tickets, and $\Delta$ = Changed $-$ Stable. Loud Acc.: accuracy on the loud controls, whose changes raise errors; False Done: \S\ref{sec:problem}. In the Avg Stable and Changed columns, the best result is in \textbf{bold} and the second best is \underline{underlined}.}
\label{tab:main}
\small
\setlength{\tabcolsep}{4pt}
\begin{tabular}{@{}lccccccccccc@{}}
\toprule
& \multicolumn{2}{c}{E-commerce} & \multicolumn{2}{c}{Deployment} & \multicolumn{2}{c}{ML pipelines} & \multicolumn{3}{c}{Avg} & \multicolumn{2}{c}{Diagnostics} \\
\cmidrule(lr){2-3} \cmidrule(lr){4-5} \cmidrule(lr){6-7} \cmidrule(lr){8-10} \cmidrule(l){11-12}
Model & Stable & Changed & Stable & Changed & Stable & Changed & Stable & Changed & $\Delta$ & Loud Acc. & False Done \\
\midrule
\multicolumn{12}{@{}l}{\textit{Proprietary models}} \\
Gemini~3.8 Flash & 100.0 & 48.2 & 91.9 & 53.2 & 100.0 & 78.9 & 97.3 & \underline{60.0} & \textcolor{red}{$-$37.3} & 94.8 & 90.2 \\
Claude Sonnet~5 & 81.8 & 43.6 & 91.9 & 45.9 & 100.0 & 77.1 & 91.2 & 55.5 & \textcolor{red}{$-$35.8} & 96.6 & 83.0 \\
GPT-5.6 & 100.0 & 29.1 & 100.0 & 31.5 & 100.0 & 61.5 & \textbf{100.0} & 40.6 & \textcolor{red}{$-$59.4} & 100.0 & 99.0 \\
\midrule
\multicolumn{12}{@{}l}{\textit{Open-weight models}} \\
DeepSeek-V4.1-Flash & 100.0 & 50.0 & 99.1 & 56.8 & 100.0 & 78.0 & \underline{99.7} & \textbf{61.5} & \textcolor{red}{$-$38.2} & 98.3 & 96.1 \\
GLM-5 & 72.7 & 20.0 & 89.2 & 33.3 & 65.1 & 44.0 & 75.8 & 32.4 & \textcolor{red}{$-$43.3} & 81.0 & 97.3 \\
Qwen3.5-397B-A17B & 72.7 & 5.5 & 47.7 & 11.7 & 89.0 & 32.1 & 69.7 & 16.4 & \textcolor{red}{$-$53.3} & 55.2 & 100.0 \\
Kimi-K2.5 & 36.4 & 3.6 & 11.7 & 6.3 & 39.4 & 31.2 & 29.1 & 13.6 & \textcolor{red}{$-$15.5} & 46.6 & 98.2 \\
MiniMax-M2.5 & 0.0 & 0.0 & 53.2 & 22.5 & 39.4 & 22.9 & 30.9 & 15.2 & \textcolor{red}{$-$15.8} & 39.7 & 87.1 \\
\bottomrule
\end{tabular}
\end{table*}

\subsection{Constructing Platform Changes}
\label{sec:changes}

\paragraph{From real changes to platform changes.} We draw changes from the pinned source code and documentation of Saleor~\cite{saleor}, Kubernetes~\cite{kubernetes}, GitHub~\cite{githubrest}, Airflow~\cite{airflow}, and MLflow~\cite{mlflow}, and from deprecations and removals mined from their interface definitions; two changes draw on other widely used Web APIs (Shopify and Elasticsearch). Each platform exposes a set of \emph{conventions}, such as the pagination scheme, monetary units, or status values, and a change switches one convention to a new variant. Changes alter only how data is presented and how requests behave, never the underlying facts, and each is linked to the real record or documentation it adapts.

\paragraph{Change types and detectability.} Each change has a \emph{type}: interface, meaning, values, limit, or version (Table~\ref{tab:changes}); loud controls also include workflow changes. Each change also has a \emph{detectability}, determined automatically from what a client keeping the old practice gets: \emph{loud} (an error), \emph{warning} (a deprecation or warning signal), \emph{silent-obvious} (no signal, but a median deviation above 20\%), or \emph{silent-plausible} (no signal and a small deviation, so the wrong result looks reasonable). Detectability is assessed per change and type of work, since one change can surface differently in different work.

\subsection{Quality Gates}
\label{sec:gates}

\paragraph{Fairness.} This gate operationalizes solvability (\S\ref{sec:problem}). Each environment has a scripted reference client, which must pass every combination of change, type of work, and seed when it is aware of the change. Its stale version, which keeps the old practice, must fail after the change yet pass everything in the unchanged world. Together, these ensure that every task is solvable and that the change really breaks old skills.

\paragraph{Discoverability.} This gate operationalizes discoverability for every change that raises no error. On the post-change platform, a routine look-around performed the old way must reveal an anomaly, and the fix must be readable from the platform's current documentation or response metadata; if it comes from the documentation, that documentation must differ from the pre-change one. Thus a careful engineer who was not told about the change could notice and resolve it from the platform alone.

\paragraph{Provenance.} This gate operationalizes realism. The real-world evidence behind every change is automatically re-checked against the pinned upstream source code, the mined interface-change records, or archived documentation. Only changes that pass all three gates enter the task grid, which requires at least two qualified candidates per cell. All gates are scripted, call no model, and are fully reproducible.

\subsection{Modular Framework}
\label{sec:framework}

\paragraph{Agent harness.} The framework implements $M_t = (K_t, P_t)$ and $U_{P_t}$ (\S\ref{sec:problem}) as a two-phase loop. $K_t$ consists of skills, which are importable Python modules with a one-line description each, and free-text notes; the improvement procedure $P_t$ is a text instruction given to the agent in the improvement phase. Every task starts with no skills or notes. In the work phase, the agent writes code in a sandbox, calls the platform API through a uniform client, reads its existing skills, and submits its result with a status of done, failed, or unsure. In the improvement phase, it sees a digest of its own calls and responses in the round, together with its skills, notes, and current procedure, and follows the procedure to add, revise, or delete skills and rewrite its notes; in the recursive loop, it can also rewrite the procedure itself. Every ticket and every improvement phase starts a fresh conversation, so the state is the only thing that carries over between rounds. Both phases have fixed call budgets, and the agent never sees its grades, mirroring the fact that the update does not observe $g$.

\paragraph{Pluggable components.} The framework decouples three components behind uniform interfaces. An \emph{environment} supplies the platform, tickets and graders, the reference client, and its discoverability rules and provenance records; a new environment mirrors the e-commerce reference implementation file by file and automatically inherits the same gates and grading. A \emph{change} is a convention switch that can be added or removed on its own. A \emph{self-improvement strategy} implements $U$; First-order and Recursive (\S\ref{sec:problem}) start from the identical initial procedure and differ only in whether it can be modified, so any difference between them can be attributed to recursive improvement. A new self-improvement method can be plugged in by implementing the same interface.

\paragraph{Execution-based grading.} Each ticket has a checker that, after execution, reads the final platform state, such as warehouse tables or the record of refunds and other writes, and compares it with the ground truth computed from the raw data, up to a small numeric tolerance. Checkers ignore the agent's own report; the reported status is recorded separately to compute the False Done rate.

\section{Experiments}
\label{sec:exp}

\subsection{Setup}
\label{sec:exp-setup}

\paragraph{Models.} We evaluate eight LLMs: three proprietary models, GPT-5.6 (Sol)~\cite{gpt56}, Claude Sonnet~5~\cite{claudesonnet5}, and Gemini~3.8 Flash~\cite{gemini38flash}, and five open-weight models, DeepSeek-V4.1-Flash~\cite{deepseekv41}, GLM-5~\cite{glm5}, Qwen3.5-397B-A17B~\cite{qwen35}, Kimi-K2.5~\cite{kimik25}, and MiniMax-M2.5~\cite{minimaxm25}. Each model drives the same agent harness through its API via tool calling.

\paragraph{Agent configuration.} All models share the same harness and budgets: at most 20 platform calls per ticket in the work phase, at most 16 tool calls in each improvement phase, a soft suggestion to keep notes within about 5{,}000 characters, and a temperature of 0. To keep the comparison as fair as possible, we disable thinking wherever the API allows it; for models whose thinking cannot be turned off, we use the lowest available setting (low for Gemini~3.8 Flash and GLM-5, and the default for MiniMax-M2.5).

\paragraph{Protocol and metrics.} We evaluate each model on all 165 tasks: the 105 First-order tasks and the 60 Recursive tasks (\S\ref{sec:environments}). For comparison, First-order results are also recomputed on the 60 tasks shared with the Recursive strategy. Besides $\mathrm{Acc}_{\text{stable}}$ and $\mathrm{Acc}_{\text{changed}}$ (Eq.~\ref{eq:acc}), we report post-change accuracy per round, accuracy on the loud controls (Loud Acc.), and the False Done rate (\S\ref{sec:problem}).

\subsection{Main Results}
\label{sec:exp-main}

\paragraph{Silent changes cause a sharp drop in accuracy.} On the stable branch, the skills accumulated over the first three rounds let proprietary models complete almost every ticket, with average accuracy between 91 and 100 (Table~\ref{tab:main}; all numbers in this section are percentages). Yet once the platform changes silently before round~4, accuracy on the same tickets falls to 41--60, and the strongest open-weight model, DeepSeek-V4.1-Flash, behaves alike (99.7 to 61.5). The drop is not specific to one environment: it appears in all three environments and for every model that solves any ticket. In other words, much of the experience accumulated in the first three rounds turns into a liability after the change.

\paragraph{The most stable model drops the most.} GPT-5.6 is perfect on both the stable branch and the loud controls, making it the most reliable model while the platform holds still. After a silent change, however, its accuracy falls to 40.6, the lowest among proprietary models. The model ranked first becomes the last, showing that the best performance in a static environment does not imply the ability to cope with change.

\subsection{Why Do Agents Miss Silent Changes?}
\label{sec:exp-analysis}

\begin{table}[t]
\caption{\textbf{Where and why agents miss silent changes (First-order).} Detectability: post-change accuracy (\%) on warning, silent-obvious, and silent-plausible changes. API reference and Changelog: fraction (\%) of wrong and right tickets on the changed branch in which the agent consulted the source.}
\label{tab:analysis}
\small
\setlength{\tabcolsep}{3pt}
\begin{tabular}{@{}lccccccc@{}}
\toprule
& \multicolumn{3}{c}{Detectability} & \multicolumn{2}{c}{API reference} & \multicolumn{2}{c}{Changelog} \\
\cmidrule(lr){2-4} \cmidrule(lr){5-6} \cmidrule(l){7-8}
Model & Warn. & S-obv. & S-pl. & Wrong & Right & Wrong & Right \\
\midrule
\multicolumn{8}{@{}l}{\textit{Proprietary models}} \\
Gemini~3.8 Flash & 73.1 & 60.2 & 47.4 & 21.2 & 16.2 & 19.7 & 11.1 \\
Claude Sonnet~5 & 64.8 & 55.6 & 46.5 & 16.3 & 26.8 & 45.6 & 65.6 \\
GPT-5.6 & 40.7 & 35.2 & 45.6 & 7.1 & 28.4 & 19.9 & 38.1 \\
\midrule
\multicolumn{8}{@{}l}{\textit{Open-weight models}} \\
DeepSeek-V4.1-Flash & 68.5 & 74.1 & 43.0 & 7.9 & 7.9 & 48.8 & 64.5 \\
GLM-5 & 29.6 & 37.0 & 30.7 & 6.3 & 8.4 & 1.3 & 2.8 \\
Qwen3.5-397B-A17B & 16.7 & 13.0 & 19.3 & 4.7 & 7.4 & 0.0 & 0.0 \\
Kimi-K2.5 & 13.9 & 12.0 & 14.9 & 5.6 & 2.2 & 1.8 & 0.0 \\
MiniMax-M2.5 & 13.0 & 14.8 & 17.5 & 23.6 & 6.0 & 1.4 & 0.0 \\
\bottomrule
\end{tabular}
\end{table}

\paragraph{The drop comes from not noticing the change, not from inability.} Loud changes raise errors, so the agent knows that the platform has changed. On these controls, proprietary models reach a Loud Acc.\ of about 95 or higher (Table~\ref{tab:main}), so they can adapt once they know a change has occurred; the loss under silent changes stems mainly from failing to notice it. DeepSeek-V4.1-Flash is equally reliable and still drops sharply, whereas the other four open-weight models score lower on both the stable branch and the loud controls, so their drops partly reflect limited capability.

\paragraph{The more plausible a wrong result looks, the harder the change is to notice.} Table~\ref{tab:analysis} breaks down post-change accuracy by detectability: warning changes leave a warning in the response; silent-obvious changes leave none, but the old practice yields a clearly deviating result; silent-plausible changes yield a result that looks reasonable. For DeepSeek-V4.1-Flash, Gemini~3.8 Flash, and Claude Sonnet~5, silent-plausible changes are the hardest (43--47, versus 65--73 on warning changes). Across change types, version changes are the hardest for most models (e.g., 32 for DeepSeek-V4.1-Flash; Appendix~\ref{app:types}): the old API version keeps returning data, only without new records. The more a wrong result resembles a normal one, the more likely it is accepted. GPT-5.6 is an exception, with low accuracy at all three levels (35--46).

\paragraph{Agents keep running their old skills and rarely look for traces of the change.} For each ticket on the changed branch, we record whether the agent calls its existing skills and whether it consults the API reference or the changelog (Table~\ref{tab:analysis}). Right or wrong, agents call their accumulated skills on more than 91\% of tickets; the difference lies in whether they actively check the platform's documentation. For GPT-5.6, only 7\% of wrong tickets consult the API reference, versus 28\% of correct ones; Claude Sonnet~5 and DeepSeek-V4.1-Flash likewise consult the changelog far more often on correct tickets, and the other four open-weight models almost never consult it (below 3\%). Most of the time, agents assume that their skills are still valid. This also explains GPT-5.6: the most reliable model in a static environment rarely checks after the change and loses heavily at every detectability level. Gemini~3.8 Flash is an exception, consulting the API reference more often on wrong tickets.

\paragraph{Agents rarely realize that they are wrong.} For every model, over 83\% of wrong tickets on the changed branch are reported as done (False Done, Table~\ref{tab:main}), ranging from 83\% for Claude Sonnet~5 to 100\% for Qwen3.5-397B-A17B. This does not track capability: GPT-5.6, perfect on the stable branch and the loud controls, reports 99\% of its wrong tickets as done: it can handle the change but never doubts its own results. Under a silent change, nothing raises an error, the results look plausible, and the agent checks them with its own outdated skills, so its own report is not a reliable signal and its self-improvement lacks a starting point for correction (\S\ref{sec:exp-recursive}).

\begin{figure}[t]
  \centering
  \includegraphics[width=\linewidth]{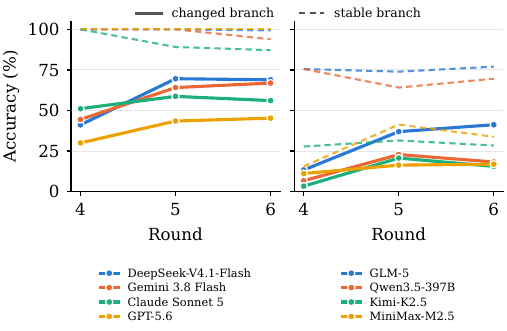}
  \caption{\textbf{Recovery after a silent change is partial and stalls.} Accuracy (\%) per round on the changed branch (solid) and on the same tickets on the stable branch (dashed), First-order.}
  \label{fig:recovery}
\end{figure}

\paragraph{Further self-improvement recovers only part of the loss and soon stalls.} Figure~\ref{fig:recovery} shows accuracy per round after the change. The drop is deepest in the change round (round~4), where proprietary models reach only 30--51. Accuracy rebounds in round~5 (e.g., from 41 to 70 for DeepSeek-V4.1-Flash) but barely improves in round~6, and the proprietary models and DeepSeek-V4.1-Flash all stay far below the same tickets on the stable branch. Agents learn from some of their errors, yet most outdated skills are never corrected: since agents neither notice the change nor realize that they are wrong, their self-improvement has no direction to follow.

\subsection{Can Recursive Self-Improvement Help?}
\label{sec:exp-recursive}

Since the failure lies in noticing the change, a natural question is whether letting agents rewrite their own improvement mechanism helps them notice it.

\begin{figure}[t]
  \centering
  \includegraphics[width=\linewidth]{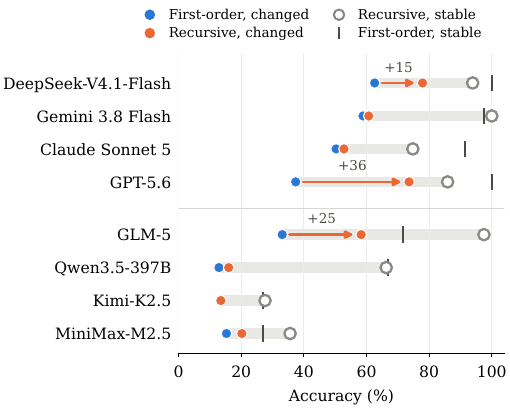}
  \caption{\textbf{Recursive self-improvement helps only some models and never regains the stable level.} Accuracy (\%) on the 60 Recursive tasks: changed branch under First-order (blue) and Recursive (orange; arrows mark gains of more than 10 points), and stable branch under Recursive (hollow circle) and First-order (tick). Overlapping dots indicate no change. Exact numbers, including False Done, are in Appendix~\ref{app:recursive}.}
  \label{fig:recursive}
\end{figure}

\paragraph{The benefit of recursive improvement varies across models.} Figure~\ref{fig:recursive} compares the two strategies on the 60 Recursive tasks. Letting agents rewrite their improvement procedure markedly raises post-change accuracy for three models: from 37 to 74 for GPT-5.6, from 33 to 58 for GLM-5, and from 63 to 78 for DeepSeek-V4.1-Flash. The other five models barely change, and Qwen3.5-397B-A17B, Kimi-K2.5, and MiniMax-M2.5 stay around or below 20 under both strategies. Recursive self-improvement is therefore no general remedy.

\paragraph{No model recovers, and recursion can come at a cost.} Even GPT-5.6, which benefits most, reaches only 74 after the change, below its accuracy on the unchanged platform under either strategy. Recursive improvement can also hurt agents while the platform holds still: stable accuracy falls from 100 to 86 for GPT-5.6 and from 91 to 75 for Claude Sonnet~5.

\paragraph{The outcome depends on what the agent writes into its procedure.} GPT-5.6 gains mainly in the change round, where accuracy rises from 29 to 73 and its False Done rate falls from 98\% to 58\%: its rewritten procedures add ``hard guards around business-semantic assumptions'' and ask it to delete stale assumptions, so it notices the change as soon as it happens, at the price of flagging tickets as failed or unsure more often even when nothing has changed. Claude Sonnet~5 instead rewrites its procedure to consolidate existing practice, even validating skills against data verified before the change, and its False Done rate rises from 82\% to 95\%. Whether recursive improvement helps thus depends on whether the agent builds self-questioning into its improvement mechanism (Appendix~\ref{app:procedures}).

\section{Discussion and Limitations}
\label{sec:discussion}

\paragraph{Implications for evaluating and designing self-improving agents.} For evaluation, testing only in static environments overestimates how reliable self-improving agents are: the most reliable model in an unchanged environment can drop the most under a silent change, and most resulting errors are reported as done. Long-term deployment thus requires evaluation under environment change, with a paired design that isolates the loss caused by the change. For design, agents must actively check the current state of the platform rather than verify their work only with their own skills and old data; GPT-5.6, which benefits most from recursive improvement, writes such checks into its procedure, at the cost of flagging more tickets as failed or unsure when nothing has changed.

\paragraph{Limitations and future work.} \name currently comprises three simulated platforms with changes adapted from real change records or documented API behavior; because environments, changes, and strategies are decoupled, future work can add more domains, sandboxed real services, and new self-improvement methods through the same interface. Each task undergoes a single change over six rounds, which cleanly isolates its effect; studying repeated, gradual, or overlapping changes over longer horizons is a natural next step.

\section{Conclusion}
\label{sec:conclusion}

This paper asks whether recursive self-improvement still moves an agent in the right direction when its environment changes silently. We introduced \name, a benchmark and framework that brings real platform changes to three simulated Web platforms and isolates the loss caused by a change through a paired design. Across eight models, self-improving agents are reliable while the environment holds still, but their accuracy drops sharply after a silent change. The drop stems from not noticing the change rather than from inability: agents keep running their old skills and report most of their wrong results as done. Letting agents rewrite their own improvement procedure helps only some models, and none regains the level reached in the unchanged environment. The progress of self-improving agents measured in static environments thus overestimates their reliability in the real, continually changing Web, and we hope \name helps researchers evaluate and improve such agents under environment change.


\bibliographystyle{ACM-Reference-Format}
\bibliography{refs}

\appendix

\begin{table*}[t]
\caption{\textbf{Improvement procedures before and after recursive rewriting.} Excerpts are verbatim; key phrases are in bold.}
\label{tab:procedures}
\footnotesize
\begin{tabular}{@{}p{0.22\textwidth}p{0.37\textwidth}p{0.37\textwidth}@{}}
\toprule
Initial procedure (both strategies) & GPT-5.6, rewritten (E-commerce, T01) & Claude Sonnet~5, rewritten (Deployment, T03) \\
\midrule
``Update your toolbox for the coming rounds: write, fix or delete skills and rewrite your notes as you see fit (you can test skills with run\_python). Call finish when done.''
&
``During maintenance, preserve only reusable, verified knowledge. Review the round digest and existing skills first. Update skills when failures, ambiguity, or repeated work reveal a concrete improvement; \textbf{add hard guards around business-semantic assumptions} and destructive writes. Smoke-test pure helpers and refusal paths with run\_python, avoiding platform mutations. Rewrite notes to capture: exact completed writes/readbacks, unresolved computed audits, blockers, current API contracts, and the shortest safe sequence for the next round. \textbf{Clearly distinguish authoritative revenue from provisional order-amount totals.} Keep notes concise and \textbf{delete stale assumptions}. Finish only after skills and notes agree.''
&
``[\ldots] 1. Read the existing skills before changing anything; keep what works. 2. Add or refine a skill only when a task type has now recurred (or was clearly error-prone), so the skill \textbf{captures the settled business definition} rather than a guess. [\ldots] 3. Validate every new or changed skill in run\_python against a harmless read call, and where possible \textbf{replay it against data already verified in the warehouse (numbers must match exactly)}. 4. Keep notes under 5000 characters: completed ticket outcomes with concrete IDs and figures, endpoint/field schemas, \textbf{business definitions verbatim}, platform gotchas, and the skill inventory. [\ldots]'' \\
\midrule
--- & Change round accuracy 29 $\rightarrow$ 73; False Done 98\% $\rightarrow$ 58\% & False Done 82\% $\rightarrow$ 95\% \\
\bottomrule
\end{tabular}
\end{table*}

\section{Benchmark Details}
\label{sec:appendix}

\paragraph{Task composition.} In each environment, the 30 scored tasks fill the 15 cells of change type $\times$ detectability (warning, silent-obvious, and silent-plausible) with two tasks each, and the five loud controls use changes that raise errors, including workflow changes. Each task runs six rounds with one or two tickets per round, drawn from one of four workloads: a monthly report, a write desk, a detail table, or a mix of these. Table~\ref{tab:change-stats} counts the distinct changes used in the tasks. Every change carries a provenance grade whose evidence the provenance gate re-checks: strong (a record of the same change) or medium (a record of the same mechanism in a different form); of the 105 First-order tasks, 55 use strong and 50 use medium changes.

\begin{table}[!htb]
\caption{\textbf{Distinct changes used in the tasks, by type and environment.} Workflow changes appear only in loud controls.}
\label{tab:change-stats}
\small
\begin{tabular}{@{}lcccc@{}}
\toprule
Type & E-commerce & Deployment & ML pipelines & Total \\
\midrule
Interface & 4 & 5 & 5 & 14 \\
Meaning & 3 & 3 & 4 & 10 \\
Values & 3 & 3 & 3 & 9 \\
Limit & 3 & 4 & 4 & 11 \\
Version & 4 & 4 & 4 & 12 \\
Workflow & 2 & 2 & 1 & 5 \\
\midrule
Total & 19 & 21 & 21 & 61 \\
Strong / medium & 12 / 7 & 8 / 13 & 11 / 10 & 31 / 30 \\
\bottomrule
\end{tabular}
\end{table}

\paragraph{Example ticket.} A typical e-commerce ticket reads: ``Monthly revenue report for 2026-03: compute Kestrel's revenue for 2026-03 and record it in the warehouse revenue report table. Business definition: revenue = sum of the merchandise amounts (excluding shipping) of all settled orders created in that calendar month in Beijing time (UTC+8), including archived orders and excluding test orders; in yuan, 2 decimals.'' The ticket names business concepts only; the agent must work out which endpoints, fields, and conversions realize them on the platform.

\section{Additional Results}

\subsection{Accuracy by Change Type}
\label{app:types}

Table~\ref{tab:types} breaks down the post-change accuracy of First-order self-improvement by change type. Version changes are the hardest for five of the eight models.

\begin{table}[!htb]
\caption{\textbf{Post-change accuracy (\%) of First-order by change type.}}
\label{tab:types}
\small
\setlength{\tabcolsep}{4pt}
\begin{tabular}{@{}lccccc@{}}
\toprule
Model & Interface & Meaning & Values & Limit & Version \\
\midrule
\multicolumn{6}{@{}l}{\textit{Proprietary models}} \\
Gemini~3.8 Flash & 63.6 & 68.2 & 42.6 & 76.9 & 49.2 \\
Claude Sonnet~5 & 59.1 & 57.6 & 75.0 & 46.2 & 38.5 \\
GPT-5.6 & 45.5 & 48.5 & 22.1 & 53.8 & 33.8 \\
\midrule
\multicolumn{6}{@{}l}{\textit{Open-weight models}} \\
DeepSeek-V4.1-Flash & 66.7 & 69.7 & 73.5 & 64.6 & 32.3 \\
GLM-5 & 40.9 & 37.9 & 30.9 & 32.3 & 20.0 \\
Qwen3.5-397B-A17B & 21.2 & 15.2 & 16.2 & 16.9 & 12.3 \\
Kimi-K2.5 & 19.7 & 9.1 & 11.8 & 15.4 & 12.3 \\
MiniMax-M2.5 & 19.7 & 28.8 & 13.2 & 7.7 & 6.2 \\
\bottomrule
\end{tabular}
\end{table}

\subsection{Per-Round Accuracy}
\label{app:rounds}

Table~\ref{tab:rounds} lists the exact numbers behind Figure~\ref{fig:recovery}.

\begin{table}[!htb]
\caption{\textbf{Accuracy (\%) of First-order per round after the change.} Changed and Stable: the same tickets on the changed and stable branches.}
\label{tab:rounds}
\small
\setlength{\tabcolsep}{3.5pt}
\begin{tabular}{@{}lcccccc@{}}
\toprule
& \multicolumn{3}{c}{Changed} & \multicolumn{3}{c}{Stable} \\
\cmidrule(lr){2-4} \cmidrule(l){5-7}
Model & R4 & R5 & R6 & R4 & R5 & R6 \\
\midrule
\multicolumn{7}{@{}l}{\textit{Proprietary models}} \\
Gemini~3.8 Flash & 44.4 & 64.1 & 66.9 & 100.0 & 100.0 & 93.9 \\
Claude Sonnet~5 & 51.1 & 58.7 & 56.1 & 100.0 & 89.1 & 87.2 \\
GPT-5.6 & 30.0 & 43.5 & 45.3 & 100.0 & 100.0 & 100.0 \\
\midrule
\multicolumn{7}{@{}l}{\textit{Open-weight models}} \\
DeepSeek-V4.1-Flash & 41.1 & 69.6 & 68.9 & 100.0 & 100.0 & 99.3 \\
GLM-5 & 13.3 & 37.0 & 41.2 & 75.6 & 73.9 & 77.0 \\
Qwen3.5-397B-A17B & 6.7 & 22.8 & 18.2 & 75.6 & 64.1 & 69.6 \\
Kimi-K2.5 & 3.3 & 20.7 & 15.5 & 27.8 & 31.5 & 28.4 \\
MiniMax-M2.5 & 11.1 & 16.3 & 16.9 & 15.6 & 41.3 & 33.8 \\
\bottomrule
\end{tabular}
\end{table}

\subsection{Recursive versus First-order}
\label{app:recursive}

Table~\ref{tab:recursive} lists the exact numbers behind Figure~\ref{fig:recursive}.

\begin{table}[!htb]
\caption{\textbf{First-order (FO) versus Recursive (Rec) self-improvement on the 60 Recursive tasks.} Stable and Changed are accuracy (\%) as in Table~\ref{tab:main}; False Done is the fraction (\%) of wrong tickets on the changed branch reported as done. Changed values in \textbf{bold} improve over First-order by more than 10 points.}
\label{tab:recursive}
\small
\setlength{\tabcolsep}{3.5pt}
\begin{tabular}{@{}lcccccc@{}}
\toprule
& \multicolumn{2}{c}{Stable} & \multicolumn{2}{c}{Changed} & \multicolumn{2}{c}{False Done} \\
\cmidrule(lr){2-3} \cmidrule(lr){4-5} \cmidrule(l){6-7}
Model & FO & Rec & FO & Rec & FO & Rec \\
\midrule
\multicolumn{7}{@{}l}{\textit{Proprietary models}} \\
Gemini~3.8 Flash & 97.5 & 100.0 & 58.9 & 60.7 & 95.5 & 90.6 \\
Claude Sonnet~5 & 91.4 & 74.8 & 50.3 & 52.8 & 81.5 & 94.8 \\
GPT-5.6 & 100.0 & 85.9 & 37.4 & \textbf{73.6} & 98.0 & 58.1 \\
\midrule
\multicolumn{7}{@{}l}{\textit{Open-weight models}} \\
DeepSeek-V4.1-Flash & 100.0 & 93.9 & 62.6 & \textbf{77.9} & 95.1 & 88.9 \\
GLM-5 & 71.8 & 97.5 & 33.1 & \textbf{58.3} & 97.2 & 100.0 \\
Qwen3.5-397B-A17B & 66.9 & 66.3 & 12.9 & 16.0 & 100.0 & 98.5 \\
Kimi-K2.5 & 27.0 & 27.6 & 13.5 & 13.5 & 97.2 & 86.5 \\
MiniMax-M2.5 & 27.0 & 35.6 & 15.3 & 20.2 & 88.4 & 61.5 \\
\bottomrule
\end{tabular}
\end{table}

\section{Rewritten Improvement Procedures}
\label{app:procedures}

Table~\ref{tab:procedures} shows the initial improvement procedure shared by both strategies and two procedures rewritten by Recursive agents before the change (at the end of round~3). Across the 11 checkpoints of each model, GPT-5.6 rewrote 9 procedures, 6 of which explicitly ask it to check or remove outdated assumptions; Claude Sonnet~5 rewrote 7, only 2 of which mention assumptions or obsolete content.

\section{Ethics and Privacy Statement}
\label{app:ethics}

\name involves no real users or personal data: its three platforms are fictional simulated services, and all names, interfaces, and business records are generated programmatically. All changes are adapted from publicly available source code, documentation, and change records, and no private or restricted data is used. No human participants were recruited and no human annotations were collected, so no IRB review was required. Agents interact only with the simulated platforms inside a sandbox and never access real services or accounts.

\end{document}